\documentclass[preprint,12pt]{elsarticle}
\biboptions{numbers,sort&compress}

\usepackage{booktabs}
\usepackage{graphicx}
\usepackage{placeins}
\usepackage{xurl}
\usepackage[hidelinks]{hyperref}
\usepackage{amssymb}
\usepackage{amsmath}

\journal{Nuclear Physics B}

\begin{document}

\begin{frontmatter}



\title{Is AI for Humanity or Humanity for AI? A Multidimensional Framework for Assessing Human Benefits, Resource Costs, and Societal Risks} 




\author[aff1]{Md. Najib Hasan\corref{cor1}}
\ead{mxhasan39@shockers.wichita.edu}

\author[aff2]{Mst. Jannatun Ferdous Rain}
\ead{jannatulferdousrain@gmail.com}

\author[aff3]{Nazmul Siddique}
\ead{nh.siddique@ulster.ac.uk}

\cortext[cor1]{Corresponding author}

\affiliation[aff1]{
    organization={Wichita State University},
}

\affiliation[aff2]{
    organization={Begum Rokeya University, Rangpur},
}

\affiliation[aff3]{
    organization={Ulster University},
}
\begin{abstract}
The rapid advancement of artificial intelligence (AI) has generated
substantial opportunities for human productivity, scientific discovery,
and economic development. However, its growing demands for financial,
intellectual, computational, and environmental resources, alongside
employment displacement, societal inequality, and intellectual
dependency, raise a fundamental question: does AI genuinely serve
human development? This study presents a comprehensive quantitative
assessment of AI's benefits and burdens through a structured evidence
synthesis comprising 237 records, including 207 quantitative
observations. We propose the AI--Human Balance (AIHB) framework,
a mathematically defined, multidimensional assessment approach
integrating human benefits, resource costs, risks, equity, and human
autonomy. The framework employs uncertainty-aware, noncompensatory
decision criteria to prevent performance improvements from
overshadowing unacceptable societal costs or deterioration of human
capabilities. We evaluate the framework through 24,000 Monte Carlo
simulation trials and 48,000 comparative assessments across education
and software engineering, considering human-only, AI-only,
conventional human--AI, and guarded human--AI configurations.
The synthesized evidence reveals substantial productivity gains
alongside increasing resource demands, employment uncertainty,
distributional disparities, and potential reductions in independent
learning. Simulation results demonstrate that 84.5\% of
quality-favorable comparisons fail to establish complete numerical
AIHB acceptability. Under dependency scenarios, conventional AI
assistance improves immediate task quality by approximately 11
points while reducing independent knowledge retention by
approximately 12 points. In contrast, guarded collaboration
maintains positive retention effects. These findings highlight the
limitations of performance-centric AI evaluation and establish
AIHB as a structured foundation for assessing whether AI advancement
contributes to sustainable, equitable, and human-centered progress.
\end{abstract}

\end{frontmatter}

\section{Introduction}
\label{sec:introduction}
\noindent
Artificial intelligence (AI) has transformed education, healthcare,
industry, scientific research, and human decision-making. Recent
advancements in machine learning, deep learning, and large language
models (LLMs) have enabled AI systems to perform increasingly complex
tasks that previously required substantial human expertise, intellectual
effort, and time. Empirical studies have demonstrated improvements
in professional productivity, scientific discovery, and knowledge
accessibility \cite{noy2023experimental,aihbS012}. However, human--AI
collaboration does not consistently outperform the best independent
human or AI condition \cite{vaccaro2024when,becker2025measuring},
raising questions about the relationship between technological
advancement and actual human benefits.

The rapid development of AI requires substantial financial investment,
human labor, and physical resources. Beyond research and development,
AI systems depend on computational infrastructure, electricity, water,
data preparation, annotation, and continuous human supervision
\cite{stanford2026aiindex,aihbS040,aihbS019,aihbS041}.
Although computational efficiency continues to improve, increasing
demand may offset reductions in per-task resource consumption.
Moreover, conventional technological and economic assessments
often overlook the contributions and working conditions of human
labor underlying AI development \cite{aihbS020,toxtli2021quantifying}.
Consequently, technological improvements alone provide an incomplete
measure of the overall value generated by AI.

Employment transformation represents another significant societal
challenge. While AI creates new occupations and professional
opportunities, it also introduces displacement risks, changing skill
requirements, and potential reductions in entry-level employment.
The World Economic Forum projects that AI and information-processing
technologies could create approximately 11 million jobs and displace
9 million jobs by 2030 \cite{wef2025future}. Furthermore, the
International Labour Organization estimates that approximately
25\% of global employment is potentially exposed to generative AI
\cite{ilo2025generative}. Emerging employment evidence also indicates
a relative decline among younger workers in highly AI-exposed
occupations \cite{brynjolfsson2026canaries}. Although these findings
do not establish widespread AI-induced unemployment, they highlight
the importance of investigating whether newly created opportunities
are accessible to displaced workers and equitably distributed
across socioeconomic populations.

Beyond employment and resource consumption, a fundamental concern
is the influence of AI on human intellectual development.
Contemporary AI systems can generate complete mathematical solutions,
software implementations, and scientific explanations without
requiring users to engage with the underlying principles.
While such capabilities improve immediate task completion, excessive
delegation may reduce opportunities to acquire foundational knowledge,
critical thinking, and independent problem-solving skills.

This concern is particularly important in fundamental disciplines
such as mathematics, physics, statistics, programming, and engineering,
where advanced competence depends on progressively developing
underlying knowledge. Experimental studies have demonstrated that
unrestricted AI assistance can improve immediate task performance
while negatively affecting subsequent independent learning
\cite{bastani2025generative,aihbS124}. Conversely, structured
AI-assisted interventions can support meaningful learning when
appropriately designed \cite{aihbS125,aihbS053}. The interaction between employment transformation and foundational
skill acquisition may introduce a further challenge. As AI automates
tasks traditionally performed by novice workers, opportunities to
develop practical expertise may become increasingly limited.
Simultaneously, excessive educational reliance on AI may weaken
the independent capabilities necessary to understand, verify,
and supervise advanced technological systems. Whether these
mechanisms create long-term or intergenerational dependency remains
an important empirical question. These developments raise a fundamental question:
\textit{Is AI for humans, or are humans increasingly adapting
themselves to serve AI?}

To investigate this question, we propose the \textbf{AI--Human
Balance (AIHB)} framework, a multidimensional assessment approach
that jointly evaluates human benefits, resource costs, risks,
equity, and human autonomy. The framework integrates structured
quantitative evidence synthesis with simulation-based evaluation
of human-only, AI-only, conventional human--AI, and guarded
human--AI collaboration. Rather than equating technological
performance with human progress, AIHB investigates whether
AI-generated benefits justify their associated investments and
consequences while preserving independent human capabilities.

\subsection{Problem Statement}
\label{sec:problem_statement}
\noindent
Existing AI assessments predominantly emphasize predictive
performance, productivity, economic value, and automation
efficiency. Let $\mathcal{P}(m)$ represent a conventional
performance indicator for an AI operating mode $m$, and let
$H$ denote the human-only baseline. Technological improvement
is commonly characterized by

\begin{equation}
    \Delta \mathcal{P}(m)
    = \mathcal{P}(m)-\mathcal{P}(H) > 0.
\end{equation}
\noindent 
However, improved technological performance does not necessarily
establish human-centered progress, such that

\begin{equation}
    \Delta \mathcal{P}(m)>0
    \;\nRightarrow\;
    \mathcal{A}(m \mid \mathcal{X})=1,
\end{equation}
\noindent 
where $\mathcal{A}(m \mid \mathcal{X})=1$ denotes acceptable
human-centered advancement within an evaluation context
$\mathcal{X}$. Establishing such acceptability requires a
multidimensional assessment of human benefits ($B$), resource
costs ($C$), risks ($R$), equity ($E$), and human autonomy ($A$).

Existing human-centered AI and risk management frameworks
provide important foundations~\cite{aihbS036,aihbS037,aihbS135},
but integrating these dimensions into a comparative and
operational assessment remains a challenge. Therefore, this
study addresses the problem of determining whether AI generates
meaningful human benefits without imposing unacceptable resource
burdens, societal risks, distributional inequalities, or
deterioration of independent human capabilities. To address this
gap, we propose the AI--Human Balance (AIHB) framework.

\subsection{Research Questions}
\label{subsec:research_questions}
\noindent
This study investigates the following research questions:

\begin{itemize}

    \item \textbf{RQ1:} What measurable benefits has AI
    generated for humanity?

    \item \textbf{RQ2:} Do AI-generated benefits justify
    the associated resource costs and risks?

    \item \textbf{RQ3:} How does AI affect employment
    and societal equity?

    \item \textbf{RQ4:} How does AI influence foundational
    learning and human autonomy?

    \item \textbf{RQ5:} How can AI advancement and human
    development be systematically assessed?

\end{itemize}

\subsection{Research Contributions}
\label{subsec:research_contributions}
\noindent
The principal contributions of this study are as follows:

\begin{itemize}

    \item We conduct a structured quantitative investigation
    of AI-related benefits, resource investments, employment
    transformation, societal risks, inequality, and
    intellectual dependency.

    \item We propose AIHB, a mathematically defined
    multidimensional framework for evaluating the balance
    between AI advancement and human development.

    \item We establish measurable indicators and comparative
    experimental protocols for assessing immediate performance,
    independent reasoning, knowledge retention, knowledge
    transfer, and appropriate reliance.

    \item We introduce a noncompensatory decision mechanism
    that prevents performance improvements from overriding
    unacceptable resource burdens, risks, inequalities,
    or deterioration of human capabilities.

    \item We evaluate the framework through controlled
    simulations across education and software engineering,
    investigating its decision behavior, statistical
    reliability, and threshold sensitivity.

\end{itemize}
\section{Related Work}
\label{sec:related_work}
\noindent
Existing research examines AI from technological, economic,
environmental, and societal perspectives. Although substantial
evidence demonstrates its potential benefits, concerns regarding
resource consumption, employment transformation, inequality,
and human intellectual autonomy motivate a more integrated
assessment of AI advancement.

\subsection{AI Benefits and Human--AI Complementarity}
\noindent
AI has demonstrated considerable potential to improve productivity,
healthcare, education, scientific discovery, and sustainable
development. \citet{vinuesa2020role} examined the contribution
of AI toward achieving the United Nations Sustainable Development
Goals, identifying both enabling and inhibiting effects.
Experimental studies have also demonstrated improvements in
professional writing, customer support, and software development
\cite{noy2023experimental,aihbS012,aihbS051,aihbS110}.

However, the effectiveness of AI assistance varies across tasks
and user populations. \citet{aihbS048} identified a jagged
technological frontier, where AI improved performance on tasks
within its capabilities but could reduce performance beyond
this boundary. Similarly, \citet{becker2025measuring} reported
that AI assistance increased task completion time among experienced
software developers working on familiar repositories.

A meta-analysis by \citet{vaccaro2024when} further demonstrated
that human--AI collaboration does not consistently outperform
the best independent human or AI condition. These findings
distinguish \emph{human augmentation}, which improves human
performance through AI assistance, from \emph{human--AI
complementarity}, which requires collaborative performance to
exceed the better independent alternative. Consequently, AI
effectiveness must be evaluated relative to task characteristics,
human expertise, implementation conditions, and appropriate
comparators.

\subsection{Employment Transformation and Economic Consequences}
\noindent
The relationship between technological advancement and employment
has been extensively investigated in economics.
\citet{acemoglu2019automation} distinguished between the
displacement of human labor through automation and the
reinstatement of labor demand through newly created tasks.
Their framework demonstrates that productivity growth does
not necessarily generate proportional employment growth.

Within the context of AI, \citet{acemoglu2022artificial}
identified increasing demand for AI-related occupations alongside
reduced recruitment in certain non-AI positions.
Similarly, \citet{alekseeva2021demand} reported wage premiums
associated with AI-related skills, illustrating the emergence
of new employment opportunities and changing skill requirements.

Recent generative AI studies provide heterogeneous findings.
\citet{aihbS049} identified changes in work organization and
task allocation without substantial short-term effects on
earnings or recorded working hours. Conversely,
\citet{brynjolfsson2026canaries} reported relative employment
declines among younger workers in highly AI-exposed occupations.

Institutional assessments similarly identify occupational
exposure, emerging employment opportunities, and displacement
risks \cite{ilo2025generative,wef2025future}. Nevertheless,
occupational exposure, projected displacement, announced job
reductions, and realized employment losses represent distinct
forms of evidence. Furthermore, task-level productivity gains
cannot be directly extrapolated into economy-wide benefits
\cite{aihbS077}.

These studies emphasize the importance of assessing employment
transformation through job accessibility, workforce mobility,
reskilling requirements, wage distribution, and opportunities
for entry-level skill development rather than aggregate job
creation alone.

\subsection{Financial, Human, and Environmental Resources}
\noindent
The development and deployment of AI require substantial financial
investment, specialized expertise, computational infrastructure,
and human labor \cite{stanford2026aiindex,aihbS097}.
However, investment volumes and technological capabilities do
not independently establish realized economic or societal value.

Human contributions remain essential throughout the AI lifecycle,
including data collection, annotation, model development,
human feedback, evaluation, and maintenance \cite{aihbS021}.
\citet{toxtli2021quantifying} highlighted the significance of
invisible labor in crowdworking environments, demonstrating
that conventional compensation measures may overlook unpaid
activities. Related investigations identified labor vulnerabilities
and unequal working conditions within global AI data supply
chains \cite{aihbS020,aihbS045,aihbS089,aihbS092}.
AI deployment may introduce additional human responsibilities
through prompting, output verification, error correction,
and supervision.

Environmental sustainability has also emerged as a major research
concern. \citet{strubell2019energy} investigated the financial
and environmental costs of deep learning, while
\citet{aihbS018} demonstrated substantial variation in inference
energy requirements across models and tasks.
\citet{aihbS019} extended environmental assessment to AI-related
water consumption, and \citet{aihbS042} illustrated the importance
of carbon accounting boundaries.

The OECD distinguishes direct environmental impacts associated
with AI infrastructure from indirect impacts arising through
AI applications \cite{oecd2022environmental}.
Similarly, \citet{vanwynsberghe2021sustainable} distinguished
\emph{AI for sustainability} from the \emph{sustainability of AI}
itself. Recent investigations further emphasize lifecycle
assessment, operational transparency, and potential rebound
effects \cite{elsworth2025measuring,aihbS106,aihbS107}.

Collectively, these studies motivate resource accounting that
considers human effort, financial expenditure, computational
consumption, and environmental impacts relative to measurable
and acceptable human outcomes.

\subsection{Societal Risks, Reliability, and Distributional Equity}
\noindent
Despite its potential benefits, AI introduces risks associated
with unreliable recommendations, discrimination, misinformation,
privacy, and unequal access.

In healthcare, \citet{aihbS062} demonstrated how inappropriate
optimization proxies can introduce racial disparities despite
apparently effective prediction performance.
Similarly, \citet{jabbour2023measuring} showed that systematically
biased AI recommendations can reduce clinician diagnostic accuracy.
Other investigations have identified reliability limitations in
clinical prediction and AI-supported legal research
\cite{aihbS058,aihbS071,aihbS112}.

Algorithmic disparities have also been documented in facial
classification and automatic speech recognition
\cite{aihbS063,aihbS064}. \citet{selbst2019fairness} emphasized
that algorithmic fairness cannot be adequately evaluated outside
the sociotechnical environments in which automated systems operate.

Beyond algorithmic behavior, disparities in digital connectivity,
computational infrastructure, and organizational adoption
influence access to AI-generated opportunities
\cite{aihbS007,aihbS008,aihbS116,aihbS128}.
These inequalities may affect geographic regions, socioeconomic
groups, linguistic communities, and organizations differently.

Consequently, aggregate improvements in productivity or model
performance may conceal adverse outcomes for particular
populations. A human-centered assessment must therefore consider
both the magnitude and distribution of AI-generated benefits,
costs, and risks.

\subsection{Foundational Learning, Cognitive Offloading, and Human Autonomy}
\noindent
Research in cognitive psychology distinguishes immediate access
to information from durable knowledge acquisition.
\citet{roediger2006test} demonstrated that retrieval practice
supports long-term knowledge retention, highlighting the
importance of independent cognitive engagement.

Generative AI challenges this distinction by providing complete
solutions without necessarily requiring users to understand
the underlying reasoning. \citet{bastani2025generative}
demonstrated that unrestricted AI assistance improved mathematics
practice performance while negatively affecting subsequent
unaided assessments. Similarly, \citet{aihbS124} investigated
AI-assisted programming and identified potential deterioration
in independent skill formation.

Nevertheless, pedagogically structured AI assistance can
support meaningful learning. Studies involving AI-assisted
physics education, tutoring, and facilitated learning reported
positive educational outcomes
\cite{aihbS052,aihbS053,aihbS125}.
These contrasting findings suggest that educational outcomes
depend on whether AI substitutes for or supports the cognitive
processes required for learning.

The concept of \emph{cognitive offloading} provides a theoretical
foundation for investigating these effects.
\citet{risko2016cognitive} examined how individuals use external
resources to reduce cognitive demands. Although offloading can
improve efficiency, its consequences depend on the cognitive
activities delegated and the independent capabilities that
must be preserved.

\citet{aihbS015} identified associations between confidence
in generative AI and reduced self-reported critical-thinking
effort. Furthermore, cognitive forcing mechanisms and
metacognitive feedback have demonstrated potential to reduce
inappropriate reliance and answer offloading
\cite{aihbS123,aihbS121}.

The interaction between AI-mediated education and employment
automation introduces a further concern. Reduced opportunities
to acquire foundational knowledge and entry-level professional
experience may weaken the expertise required to evaluate and
supervise increasingly autonomous systems. However, current
evidence does not establish population-wide or intergenerational
skill deterioration. These observations motivate longitudinal
assessment of independent reasoning, knowledge retention,
knowledge transfer, and appropriate reliance.

\subsection{Existing Assessment Frameworks and Research Gap}
\noindent
Several frameworks have been proposed to evaluate AI beyond
conventional technical performance. \citet{aihbS036}
introduced a human-centered AI perspective emphasizing
reliability, safety, trustworthiness, and human control.
Research has also explicitly examined whether AI development
serves humans or requires humans to adapt to technological
systems \cite{aihbS035,aihbS037}.

IEEE~7010 provides a structured approach to assessing the
effects of autonomous and intelligent systems on human
well-being \cite{ieee2020wellbeing}. The NIST AI Risk Management
Framework establishes guidance for identifying, measuring,
managing, and governing AI-related risks \cite{aihbS135},
while UNESCO emphasizes responsible AI use and the preservation
of human agency in education and research \cite{aihbS073}.

Sustainable AI frameworks extend these considerations to
environmental, economic, and social consequences.
The integrated sustainable AI model for public-sector
decision-making emphasizes diversity, learning capacity,
self-organization, shared meaning, and trust
\cite{sustainableai2022integrated}.
Furthermore, \citet{rohde2024broadening} introduced the
Sustainability Criteria and Indicators for Artificial
Intelligence Systems (SCAIS) framework, comprising 19
criteria and 67 indicators.
A systematic review of 38 AI impact assessment approaches
identified substantial differences in their objectives,
methodologies, and implementation requirements
\cite{stahl2023systematic}.

While these approaches provide important foundations,
the investigated literature reveals four interconnected
research gaps:

\begin{itemize}

    \item AI-generated benefits are not consistently
    evaluated relative to the complete human, financial,
    computational, and environmental resources required
    to achieve them.

    \item Aggregate performance and economic indicators
    may conceal employment displacement, unequal benefits,
    and adverse outcomes among affected populations.

    \item Immediate AI-assisted performance does not
    necessarily represent independent learning, durable
    knowledge acquisition, or genuine human--AI
    complementarity.

    \item Further methodological development is required
    to jointly evaluate these dimensions across alternative
    human--AI interaction conditions using measurable
    indicators and explicit decision criteria.

\end{itemize}

Building upon existing assessment approaches, the proposed
AIHB framework integrates human benefits, resource costs,
risks, equity, and autonomy within a comparative mathematical
structure. Its distinguishing features are resource measurement
relative to accepted outcomes, longitudinal assessment of
independent human capabilities, explicit comparison with
human-only and AI-only alternatives, and a noncompensatory
decision mechanism that prevents improvements in one dimension
from overriding unacceptable outcomes in another.
\section{Methodology}
\label{sec:methodology}
\noindent
This study integrates structured evidence synthesis, a 
multidimensional AI--Human Balance (AIHB) framework, and 
Monte Carlo simulation to investigate whether AI generates 
sustainable human benefits relative to its resource requirements, 
societal risks, distributional consequences, and effects on 
independent human capabilities. Published evidence and synthetic 
experimental observations are analyzed separately.

\subsection{Evidence Collection and Quantitative Analysis}
\label{subsec:evidence_collection}
\noindent
Evidence was collected between December 26 and 27, 2026, 
through 40 documented discovery searches and supplementary 
source-specific verification. Peer-reviewed studies, institutional 
and governmental reports, working papers, and technical disclosures 
were selected based on relevance, methodological transparency, 
identifiable sources, and interpretable measurements. Positive, 
negative, contradictory, and null findings were retained. This 
structured evidence synthesis is exploratory rather than an 
exhaustive systematic review.

The evidence inventory comprises 237 records, including 207 
quantitative and 30 contextual records, covering financial 
investment, human intellectual effort, computational resources, 
environmental impacts, positive and negative human outcomes, 
global inequality, and human autonomy. The quantitative records 
correspond to 89 distinct source identifiers. Among these records, 
198 received qualified source-side verification, six required 
clarification or correction, and three were updated using newer 
source versions. The subsequent analysis includes 45 reconciled 
comparisons, 20 supplementary analytical inputs, and 31 derived 
indicators.

Each record preserves its source, measurement definition, unit, 
denominator, population, temporal and geographical coverage, 
uncertainty, and verification status. Compatible observations 
were compared using relative percentage change, percentage-point 
differences, and compound annual growth rates:

\begin{equation}
\begin{aligned}
    \Delta_{\%} &= 100\left(\frac{x_1}{x_0}-1\right),\\
    \Delta_{\mathrm{pp}} &= p_1-p_0,\\
    \mathrm{CAGR} &= 100\left[
    \left(\frac{x_T}{x_0}\right)^{1/T}-1\right],
\end{aligned}
\label{eq:quantitative_comparison}
\end{equation}

where the relative change and growth calculations require 
appropriate positive baseline values. Reported effect sizes 
and uncertainty intervals retain their original definitions.

Financial transactions are distinguished from expenditure, 
training from inference, direct from indirect environmental 
impacts, and observed outcomes from modeled estimates and 
projections. Employment exposure, announced layoffs, vacancies, 
and realized employment changes are not treated as interchangeable. 
Heterogeneous findings are not statistically pooled, and 
unrelated global investment and benefit measurements are not 
combined to estimate global returns. Source verification does 
not constitute independent replication of the underlying studies.

\subsection{Proposed AIHB Framework}
\label{sec:aihb_framework}
\noindent
The AIHB framework evaluates technological advancement through 
five interconnected dimensions: human benefits, resource costs, 
risks, equity, and human autonomy. The framework is represented as

\begin{equation}
    \mathrm{AIHB}(m\mid\mathcal{X})=
    (\mathbf{B}_m,\mathbf{C}_m,\mathbf{R}_m,
    \mathbf{E}_m,\mathbf{A}_m),
    \label{eq:aihb_vector}
\end{equation}

where the assessment context is defined as 
$\mathcal{X}=(d,p,\mathcal{T},v,h,b,\pi)$, representing the 
application domain, population, task set, AI configuration, 
evaluation horizon, measurement boundary, and stakeholder 
perspective.

\begin{figure}[!htbp]
    \centering
    \includegraphics[width=0.95\linewidth]
    {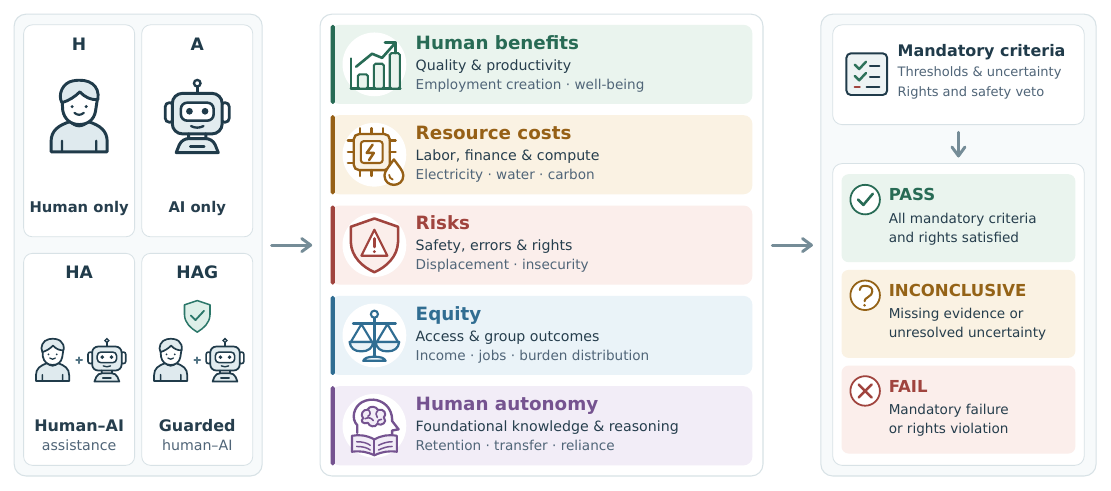}
    \caption{The proposed AIHB framework evaluates alternative 
    human and AI operating modes across five dimensions using 
    uncertainty-aware, noncompensatory decision criteria.}
    \label{fig:aihb_framework}
\end{figure}

As illustrated in Figure~\ref{fig:aihb_framework}, four 
operating modes are considered: human-only ($H$), AI-only ($A$), 
conventional human--AI collaboration ($HA$), and guarded 
human--AI collaboration ($HAG$), which incorporates independent 
reasoning, verification, and final human judgment.

For indicator $j$ with estimand $\theta_{j,m}$, the directional 
effect relative to the human-only baseline is

\begin{equation}
    \Delta_j(m;H)=s_j(\theta_{j,m}-\theta_{j,H}),
    \label{eq:directional_effect}
\end{equation}

where $s_j=1$ for indicators with higher desirable values 
and $s_j=-1$ for indicators with lower desirable values. 
Positive effects indicate improvement, while individual 
measurement units and uncertainties are preserved.

\textbf{Human Benefits.} Human benefits encompass task quality, productivity, accessibility, 
employment opportunities, and well-being. For $N_m$ assigned 
tasks with quality scores $Q_{i,m}$ and binary acceptance 
indicators $a_{i,m}$,

\begin{equation}
\begin{aligned}
    \bar{Q}_m &= \frac{1}{N_m}\sum_i Q_{i,m},\\
    N_m^{\mathrm{acc}} &= \sum_i a_{i,m},\\
    AR_m &= \frac{N_m^{\mathrm{acc}}}{N_m}.
\end{aligned}
\label{eq:human_benefits}
\end{equation}

Human productivity is measured as 
$P_m=N_m^{\mathrm{acc}}/T_m^{\mathrm{human}}$, where human 
effort includes execution, supervision, verification, and 
rework. Human--AI quality complementarity is defined as

\begin{equation}
    S_m=\bar{Q}_m-\max(\bar{Q}_H,\bar{Q}_A),
    \qquad m\in\{HA,HAG\}.
    \label{eq:complementarity}
\end{equation}

A positive $S_m$ indicates observed complementarity, although 
statistically supported superiority requires simultaneous 
uncertainty assessment against both individual modes.

\textbf{Resource Costs.} Resource costs include financial expenditure, human labor, 
computation, electricity, water, and carbon emissions. For 
resource type $r$, consumption per accepted outcome and its 
difference relative to the human-only baseline are

\begin{equation}
\begin{aligned}
    C_{r,m}^{\mathrm{acc}} &=
    \frac{\sum_i c_{r,i,m}}{N_m^{\mathrm{acc}}},\\
    \Delta C_{r,m}^{\mathrm{acc}} &=
    C_{r,m}^{\mathrm{acc}}-C_{r,H}^{\mathrm{acc}}.
\end{aligned}
\label{eq:resource_per_accepted}
\end{equation}

All attempts, including unsuccessful outputs and rework, 
contribute to resource consumption. Relative resource 
intensity is calculated as 
$C_{r,m}^{\mathrm{acc}}/C_{r,H}^{\mathrm{acc}}$ for a 
positive baseline intensity. For equivalent exposure and 
additional accepted outcomes, the incremental resource 
requirement is

\begin{equation}
    IRR_{r,m}=
    \frac{C_{r,m}^{\mathrm{total}}-C_{r,H}^{\mathrm{total}}}
    {N_m^{\mathrm{acc}}-N_H^{\mathrm{acc}}}.
    \label{eq:incremental_resource}
\end{equation}

Unavailable measurements and zero denominators remain 
undefined rather than being assigned zero consumption.

\textbf{Risks and Equity.} Risks encompass severe errors, misinformation, discrimination, 
privacy violations, employment displacement, and other 
societal harms. For binary adverse events $z_{u,k,m}$ across 
$K$ tasks per participant, participant-level risk is

\begin{equation}
    R_m^{\mathrm{person}}=
    \frac{1}{n_m}\sum_{u=1}^{n_m}
    \mathbb{I}\left(\sum_{k=1}^{K}z_{u,k,m}>0\right).
    \label{eq:person_risk}
\end{equation}

Both absolute risk and excess risk 
$\Delta R_m=R_m^{\mathrm{person}}-R_H^{\mathrm{person}}$
are evaluated.

Equity considers accessibility, income, employment opportunities, 
and subgroup-specific outcomes. For population groups 
$\mathcal{G}$, outcome disparity and the least favorable 
group-specific effect are

\begin{equation}
\begin{aligned}
    D_{j,m} &=
    \max_{g\in\mathcal{G}}\theta_{j,m,g}
    -\min_{g\in\mathcal{G}}\theta_{j,m,g},\\
    E_{j,m}^{\min} &=
    \min_{g\in\mathcal{G}}\Delta_{j,g}(m;H).
\end{aligned}
\label{eq:equity}
\end{equation}

These complementary measures identify situations where 
aggregate improvements conceal deterioration among particular 
population groups.

\textbf{Employment Transformation.} Employment creation ($J_m^+$) and displacement ($J_m^-$) 
are cross-dimensional indicators evaluated through

\begin{equation}
    J_m^{\mathrm{net}}=J_m^+-J_m^-,
    \qquad
    EDR_m=\frac{J_m^+}{J_m^-},
    \label{eq:employment_balance}
\end{equation}

where the creation-to-displacement ratio requires $J_m^->0$. 
Net employment growth is interpreted alongside successful 
occupational transitions, wage changes, reskilling requirements, 
employment stability, and entry-level opportunities. This 
distinction recognizes that newly created jobs may not be 
accessible to displaced workers and that declining entry-level 
opportunities may undermine future professional development.

\textbf{Human Autonomy and Foundational Learning.} Human autonomy encompasses foundational knowledge, independent 
reasoning, retention, novel-task transfer, appropriate reliance, 
and meaningful human control.

For unaided baseline and follow-up scores $Y_{u,m}^{(0)}$ 
and $Y_{u,m}^{(t)}$, the relative change in independent 
capability is

\begin{equation}
\begin{aligned}
    K_m^{(t)} &=
    \frac{1}{n_m}\sum_{u=1}^{n_m}
    \left(Y_{u,m}^{(t)}-Y_{u,m}^{(0)}\right),\\
    \Delta K_m^{(t)} &=K_m^{(t)}-K_H^{(t)}.
\end{aligned}
\label{eq:retention_effect}
\end{equation}

Immediate unaided assessments measure foundational learning, 
delayed assessments examine retention, and unfamiliar tasks 
evaluate knowledge transfer.

Potential intellectual dependency is investigated through

\begin{equation}
    \mathbf{D}_m^{(t)}=
    \left(\bar{Q}_m-\bar{Q}_H,\Delta K_m^{(t)}\right).
    \label{eq:dependency_vector}
\end{equation}

Positive immediate quality gains accompanied by negative 
independent capability effects indicate potential dependency, 
whereas improvement in both indicates capability-preserving 
augmentation. These patterns are descriptive and require 
uncertainty assessment before establishing substantive 
conclusions.

Overreliance is measured as incorrect advice adoption among 
initially correct judgments receiving incorrect AI advice. 
Conversely, underreliance measures correct advice rejection 
among initially incorrect judgments receiving correct advice. 
Both require eligible disagreement opportunities.

\subsection{Noncompensatory Decision Mechanism}
\label{subsec:aihb_decision}
\noindent
Unlike weighted aggregation, AIHB prevents productivity 
or quality improvements from compensating for unacceptable 
risks, excessive resource consumption, inequality, or 
deterioration in independent capabilities.

For each applicable mandatory indicator $j$, let 
$\psi_{j,m}$ denote its favorably oriented estimand, 
$\tau_j$ its acceptance threshold, and $[L_{j,m},U_{j,m}]$ 
its uncertainty interval. The indicator-level decision is

\begin{equation}
    G_{j,m}=
    \begin{cases}
        \mathrm{PASS}, & L_{j,m}\geq\tau_j,\\
        \mathrm{FAIL}, & U_{j,m}<\tau_j,\\
        \mathrm{INCONCLUSIVE}, & \text{otherwise}.
    \end{cases}
    \label{eq:indicator_gate}
\end{equation}

Indicators requiring maximum acceptable values are 
sign-reversed along with their uncertainty bounds. Missing 
mandatory evidence produces an inconclusive decision, 
whereas genuinely inapplicable indicators are excluded.

The numerical assessment fails when any applicable mandatory 
indicator fails and passes only when all applicable mandatory 
indicators in a nonempty set pass. Otherwise, the numerical 
assessment remains inconclusive. Incorporating mandatory 
governance, accountability, safety, and human rights 
requirements gives

\begin{equation}
    G_m^{\mathrm{AIHB}}=
    \begin{cases}
        \mathrm{FAIL},&
        G_m^{\mathrm{num}}=\mathrm{FAIL}
        \lor G_m^{\mathrm{rights}}=\mathrm{FAIL},\\
        \mathrm{PASS},&
        G_m^{\mathrm{num}}=\mathrm{PASS}
        \land G_m^{\mathrm{rights}}=\mathrm{PASS},\\
        \mathrm{INCONCLUSIVE},&
        \text{otherwise}.
    \end{cases}
    \label{eq:overall_aihb_decision}
\end{equation}

Among acceptable configurations, Pareto-based comparison 
identifies alternatives that are no worse on all comparable 
indicators and strictly better on at least one. Acceptance 
thresholds must be prospectively established according to 
domain-specific evidence, stakeholder requirements, and 
applicable governance standards rather than universally 
imposed.

\subsection{Experimental Design and Simulation}
\label{subsec:simulation_design}
\noindent
The candidate benchmark comprises 128 tasks across education 
(48), software engineering (48), healthcare (16), and 
information retrieval (16). The present simulation focuses 
on education and software engineering, each containing 
four alternative eight-task assessment forms, one exposure 
form, one transfer form, and eight advice-response probes.

The human conditions follow a longitudinal protocol consisting 
of unaided baseline assessment, experimental exposure, 
immediate independent assessment, Day-7 and Day-28 retention, 
and novel-task transfer. The AI-only condition provides a 
synthetic technical comparator, with three repetitions per 
task position, and is excluded from human learning assessments.

Eight prespecified scenarios investigate null effects, 
complementarity, dependency, resource overhead, unequal 
benefits, elevated risk, guardrail friction, and informative 
missingness. These scenarios represent hypothetical stress 
tests rather than empirically fitted intervention effects.

Synthetic baseline competence is generated as
$\theta_{id}=\mu_d+7g_i+u_i$, where $g_i\in\{-1,1\}$ 
represents balanced expertise groups, 
$u_i\sim\mathcal{N}(0,9^2)$, and $\mu_d=68$ and $65$ 
for education and software engineering, respectively.

The task score of individual $i$, task $j$, mode $m$, 
and assessment stage $t$ is

\begin{equation}
\begin{aligned}
    Y_{ijmt}=\mathcal{Q}_{2.5}(
    &\theta_{id}+b_t+\delta_{mt}+\gamma_{imt}\\
    &+f_{it}+\kappa_j+\epsilon_{ijmt}+\nu_{imt}),
\end{aligned}
\label{eq:simulation_score}
\end{equation}

where $b_t$, $\delta_{mt}$, $\gamma_{imt}$, $f_{it}$, and 
$\kappa_j$ represent assessment-stage, intervention, subgroup, 
form, and item effects, respectively. Task- and assessment-level 
noise have standard deviations of 12 and 3 points. 
$\mathcal{Q}_{2.5}$ rounds scores to increments of 2.5 within 
$[0,100]$. Item offsets range from $-7$ to $7$ in increments 
of two, and form offsets are $(-1.5,0,0.5,1)$.

A task is accepted when its exposure score is at least 
80, no simulated severe error occurs, and an independent 
Bernoulli acceptance condition with probability 0.96 is 
satisfied. Severe errors are generated using scenario-specific 
Bernoulli probabilities.

Simulated task duration $t_{ijm}$ incorporates domain, 
competence, scenario, and lognormal variability. Financial 
and electricity costs per task are

\begin{equation}
\begin{aligned}
    c_{ijm}^{\mathrm{fin}}
    &=\frac{w_dt_{ijm}}{60}+c_{sm}^{\mathrm{AI}},\\
    c_{ijm}^{\mathrm{energy}}
    &=\frac{0.04t_{ijm}}{60}+e_{sm}^{\mathrm{AI}},
\end{aligned}
\label{eq:simulated_resources}
\end{equation}

where $t_{ijm}$ is measured in minutes, $w_d$ is an assumed 
hourly labor valuation of USD 20 or USD 40 for education 
and software engineering, respectively, and 0.04 kW 
represents end-user device power. The scenario-specific 
terms $c_{sm}^{\mathrm{AI}}$ and $e_{sm}^{\mathrm{AI}}$ 
represent hypothetical AI service cost and electricity 
consumption.

Each of eight scenarios, two domains, and three sample sizes 
($n=24,72,240$ per human arm) is evaluated using 500 Monte 
Carlo replications, yielding

\begin{equation}
    N_{\mathrm{trials}}=8\times2\times3\times500
    =24{,}000
\end{equation}

and 48,000 collaborative contrasts ($HA-H$ and $HAG-H$), 
with a shared human baseline within each trial. Independent 
large-sample simulations of 100,000 synthetic individuals 
per human condition, scenario, and domain approximate 
population-level reference targets.

No actual human participants or live AI inference calls 
are involved.

\subsection{Statistical Evaluation and Reliability}
\label{subsec:statistical_evaluation}
\noindent
The simulation applies nine numerical acceptance criteria 
derived from the five AIHB dimensions, as summarized in 
Table~\ref{tab:simulation_thresholds}.

\begin{table}[!htbp]
    \centering
    \caption{Illustrative numerical acceptance criteria 
    used in the AIHB simulation.}
    \label{tab:simulation_thresholds}
    \small
    \begin{tabular}{lr}
        \toprule
        \textbf{Indicator} & \textbf{Threshold} \\
        \midrule
        Overall quality gain (1 gate)
        & $\geq 3$ points \\
        Day-28 capability effect (1 gate)
        & $\geq -5$ points \\
        Quality by expertise group (2 gates)
        & $\geq -5$ points \\
        Retention by expertise group (2 gates)
        & $\geq -5$ points \\
        Additional cost/accepted output (1 gate)
        & $\leq \$2$ \\
        Additional energy/accepted output (1 gate)
        & $\leq 0.02$ kWh \\
        Absolute participant severe-error risk (1 gate)
        & $\leq 5\%$ \\
        \bottomrule
    \end{tabular}
\end{table}

Welch-type confidence intervals estimate quality and 
independent capability contrasts, participant-level 
delta-method approximations estimate resource-intensity 
differences, and exact binomial intervals estimate 
severe-event risk. Bonferroni-adjusted significance levels 
are specified as $\alpha_j=0.05/9$ within each mode-specific 
numerical assessment.

Missing Day-28 scores are examined using conservative 
bounds based on the assessment score range, while incomplete 
resource observations remain unresolved. Numerical acceptance 
is reported separately from overall AIHB acceptance because 
governance and human rights requirements cannot be established 
through synthetic performance data.

Statistical evaluation considers estimation bias, root mean 
squared error (RMSE), confidence interval coverage, decision 
frequencies, and Monte Carlo standard errors:

\begin{equation}
    \mathrm{MCSE}(\hat{p})=
    \sqrt{\frac{\hat{p}(1-\hat{p})}{R}},
\end{equation}

where $R$ represents the replication count.

Instrument sensitivity analysis investigates simulated 
inter-rater reliability using intraclass correlation 
coefficients, content validity, assessment-form equivalence 
using two one-sided tests with a five-point margin, 
cut-score sensitivity, and item difficulty and discrimination. 
Stochastic calibration uses 2,000 replications per configuration, 
while threshold sensitivity examines 81 combinations of 
alternative numerical criteria.

The Python implementation preserves simulation configurations, 
random seeds (20261227 and 20261228), generated observations, 
and statistical outputs. Twenty-four automated verification 
checks assess numerical consistency, decision-rule correctness, 
missing-data handling, and reproducibility.

The simulation evaluates the internal behavior and robustness 
of AIHB under explicitly specified hypothetical conditions. 
It does not constitute empirical human-subject validation 
or establish real-world causal effects. Broader employment, 
environmental lifecycle, and intergenerational consequences 
are investigated separately through the collected evidence.
\section{Results and Analysis}
\label{sec:results}
\noindent
The AIHB assessment integrates source-based quantitative 
evidence with simulation results to investigate human benefits, 
resource investments, employment transformation, societal 
risks, inequality, and independent human capabilities. 
Observed findings, modeled estimates, projections, and 
synthetic experimental outcomes are distinguished throughout 
the analysis.

\begingroup
\setlength{\textfloatsep}{6pt}
\setlength{\floatsep}{6pt}
\setlength{\intextsep}{6pt}
\setlength{\abovecaptionskip}{3pt}
\setlength{\belowcaptionskip}{0pt}

\newcommand{\AIHBResultFig}[3]{
    \begin{figure}[!htbp]
        \centering
        \includegraphics[
            width=\linewidth,
            height=\textheight,
            keepaspectratio
        ]{Figures/Graphs/#1.pdf}
        \caption{#2}
        \label{#3}
    \end{figure}
}

\subsection{Human and Financial Investment in AI}
\label{subsec:financial_results}
\noindent
Global corporate AI investment increased from \$14.57 billion 
in 2013 to \$581.69 billion in 2025, representing a 39.92-fold 
increase and an approximately 36\% compound annual growth rate. 
Private investment reached \$344.66 billion, including 
\$170.87 billion in generative AI 
(Figure~\ref{fig:01_financial_investment}). These nested 
financial transactions are not equivalent to cumulative 
research expenditure~\cite{stanford2026aiindex}.

\AIHBResultFig
{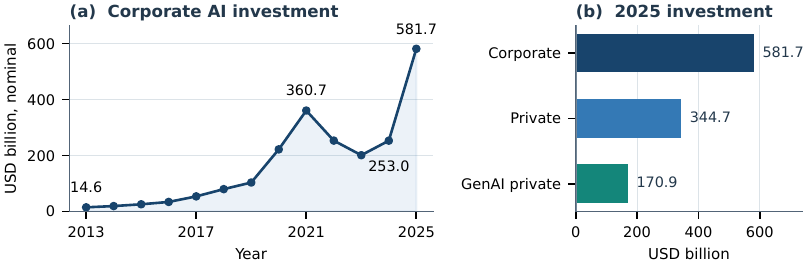}
{Historical corporate AI investment and nested investment 
categories in 2025.}
{fig:01_financial_investment}

Beyond financial investment, human labor remains essential. 
Estimated EU27 AI-related investment reached EUR 257 billion 
in 2023, with human skills accounting for approximately 41\%. 
Indexed AI publications increased from 102,000 in 2013 to 
258,000 in 2024~\cite{aihbS097,aihbS002}.

Accounting for unpaid working time reduced reported hourly 
crowdworker earnings from \$4.43 to \$3.31 and from \$3.76 
to \$2.83 in two separate studies. Surveyed data workers 
also reported financial hardship and adverse health effects
(Figure~\ref{fig:02_human_effort})
~\cite{aihbS020,toxtli2021quantifying,aihbS045}.
Publication counts and financial valuations nevertheless 
cannot establish total human labor invested in AI.

\AIHBResultFig
{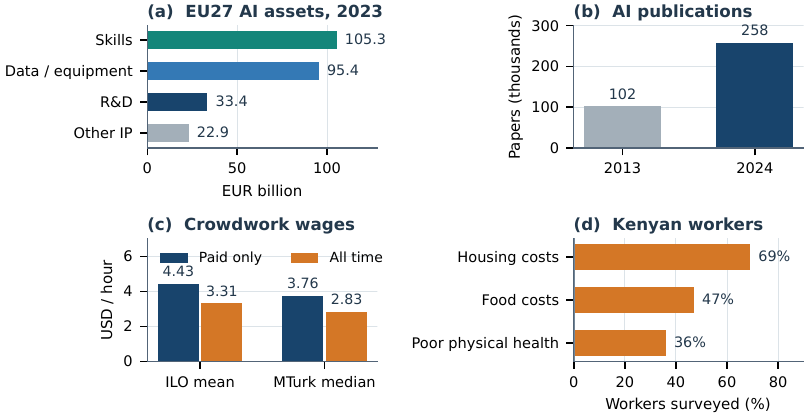}
{AI investment composition, research activity, hidden labor, 
and reported working conditions.}
{fig:02_human_effort}

\subsection{Computational and Environmental Costs}
\label{subsec:environmental_results}

Training DeepSeek-V3 required approximately 2.788 million 
H800 GPU-hours, while reported Llama 3.1 training requirements 
ranged from 1.46 million GPU-hours for the 8B model to 
30.84 million for the 405B model
~\cite{aihbS039,aihbS040}.

Global data-center electricity consumption increased from 
415 TWh in 2024 to 485 TWh in 2025 and is projected to reach 
950 TWh by 2030. US consumption increased from 76 TWh in 
2018 to 176 TWh in 2023, with projections of 325--580 TWh 
in 2028 (Figure~\ref{fig:03_compute_and_electricity}). 
These totals include non-AI workloads
~\cite{aihbS004,iea2026energyai,aihbS041}.

\AIHBResultFig
{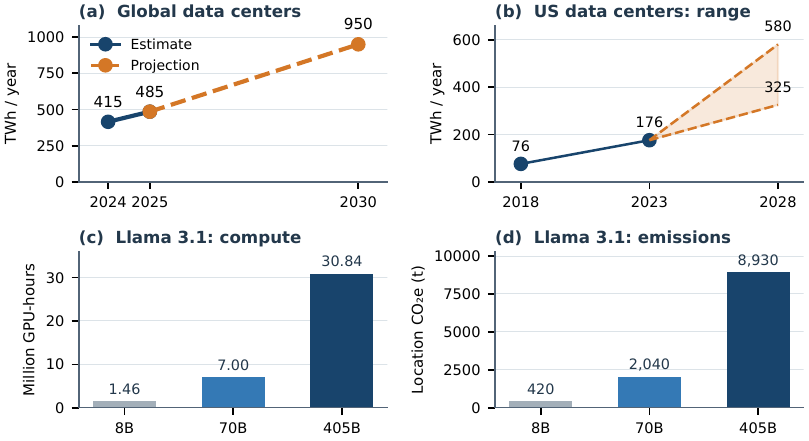}
{Data-center electricity demand, model-training computation, 
and reported training emissions.}
{fig:03_compute_and_electricity}

US data centers consumed approximately 66 billion liters 
of water directly and 800 billion liters indirectly in 2023. 
Expanding environmental accounting boundaries increased 
BLOOM's estimated emissions from 24.7 to 50.5 tonnes of 
$\mathrm{CO_2e}$ and Gemini's reported serving electricity 
and water estimates by factors of 2.4 and 2.17, respectively
~\cite{aihbS041,aihbS042,elsworth2025measuring}.

Although benchmark-matched inference prices decreased from 
\$20 to \$0.07 per million tokens, lower prices and improved 
resource efficiency do not guarantee reduced aggregate 
consumption. A hypothetical 33-fold improvement in energy 
efficiency would be offset by an equivalent increase in 
request volume (Figure~\ref{fig:04_environmental_boundaries_rebound})
~\cite{aihbS043,elsworth2025measuring}.

\AIHBResultFig
{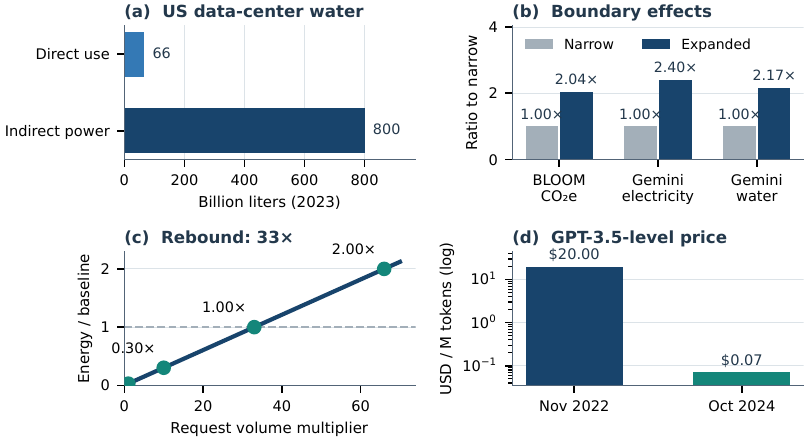}
{Water consumption, accounting boundaries, illustrative 
demand rebound, and inference-price reductions.}
{fig:04_environmental_boundaries_rebound}

AI-specific modeling studies estimated 2025 global carbon 
emissions of 32.6--79.7 million tonnes of $\mathrm{CO_2}$ 
and water consumption of 312.5--764.6 billion liters. 
Projected AI-related water withdrawals in 2027 range from 
4.2 to 6.6 billion cubic meters
(Figure~\ref{fig:20_modeled_environmental_footprints})
~\cite{aihbS105,aihbS019}.
These modeled ranges are not directly measured footprints, 
and water withdrawal is distinct from consumption.

\AIHBResultFig
{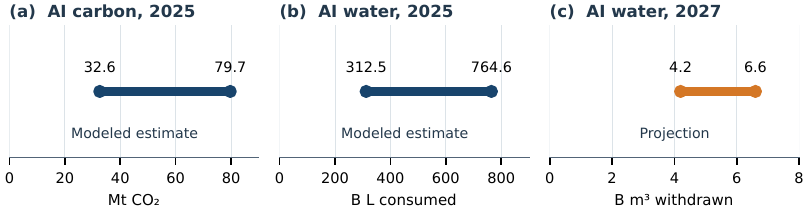}
{Modeled AI-related carbon emissions, water consumption, 
and projected water withdrawals.}
{fig:20_modeled_environmental_footprints}

\subsection{Positive and Negative Human Outcomes}
\label{subsec:human_outcomes}
\noindent
AI-assisted writing reduced task completion time by 40\% 
and improved quality by 18\%, while customer-support 
productivity increased by approximately 15\%. Software 
engineering results were heterogeneous: AI increased 
completed development tasks by 26.08\% in combined field 
experiments, whereas experienced open-source developers 
required 19\% more completion time
~\cite{noy2023experimental,aihbS012,aihbS110,
becker2025measuring}.

Clinical evidence similarly demonstrates contrasting effects. 
AI-supported breast cancer screening increased sensitivity 
from 73.8\% to 80.5\%, and some AI-enabled clinical interventions 
reported favorable mortality outcomes. Conversely, biased 
or misleading recommendations reduced diagnostic accuracy 
by approximately 11.3--14 percentage points across separate 
studies~\cite{aihbS056,aihbS126,aihbS127,
jabbour2023measuring,aihbS112}.

Reported AI incidents increased from 233 in 2024 to 362 
in 2025, although these counts lack an exposure denominator 
(Figure~\ref{fig:05_human_outcomes})
~\cite{aihbS003}.

\AIHBResultFig
{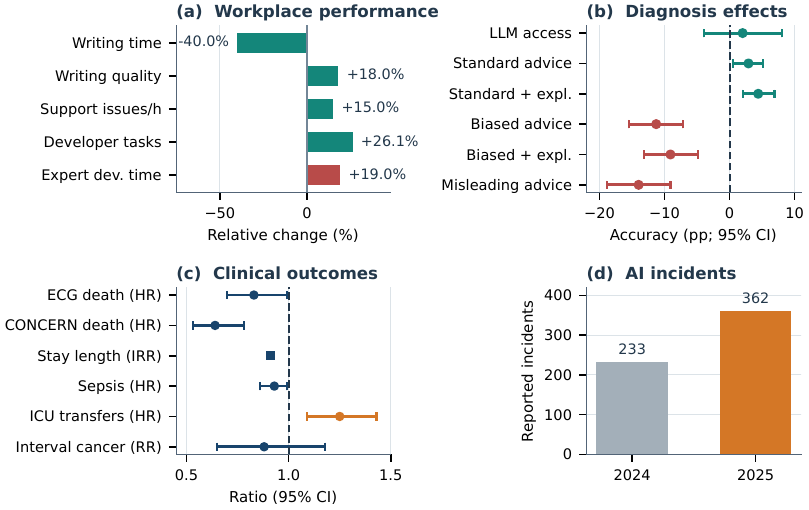}
{Contrasting workplace productivity, clinical outcomes, 
diagnostic risks, and reported AI incidents.}
{fig:05_human_outcomes}

In education, a six-week facilitated AI intervention in 
Nigeria improved composite learning by 0.31 SD and English 
performance by 0.23 SD. Tutor CoPilot improved topic mastery 
by four percentage points, increasing to nine points for 
students supported by lower-rated tutors. However, evaluated 
legal research systems exhibited hallucination rates of 
17--33\%, and a specific sepsis prediction system missed 
approximately 67\% of cases at its evaluated threshold
(Figure~\ref{fig:17_additional_education_and_reliability})
~\cite{aihbS125,aihbS053,aihbS071,aihbS058}.

\AIHBResultFig
{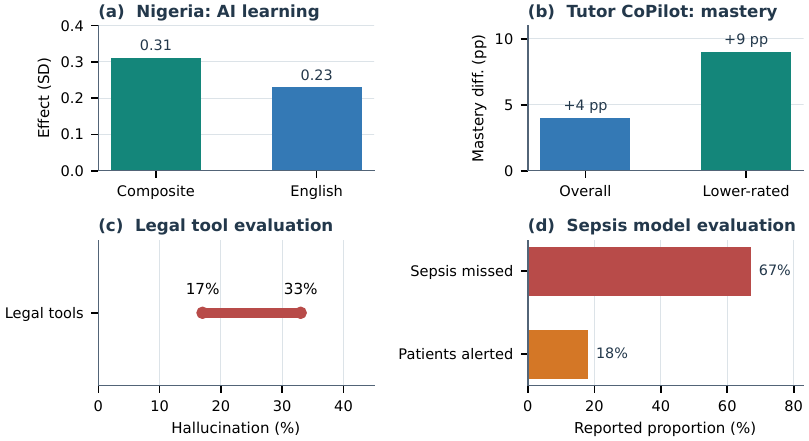}
{Educational benefits and reliability limitations across 
selected AI applications.}
{fig:17_additional_education_and_reliability}

AI has also facilitated protein structure prediction, 
materials discovery, and weather forecasting
~\cite{aihbS030,aihbS061,aihbS060}.
Nevertheless, computational discoveries and benchmark 
improvements do not independently establish experimentally 
validated discoveries or realized human welfare gains.

\subsection{Employment Transformation and Global Inequality}
\label{subsec:employment_results}
\noindent
Approximately 25\% of global employment is potentially 
exposed to generative AI, increasing to 34\% in high-income 
countries. Within high-income economies, 9.6\% of female 
employment falls within the highest exposure category, 
compared with 3.5\% of male employment
~\cite{ilo2025generative}.

The World Economic Forum projects approximately 11 million 
jobs created and nine million displaced by AI and 
information-processing technologies by 2030. These 
employer-based projections do not establish realized 
employment changes~\cite{wef2025future}.

\AIHBResultFig
{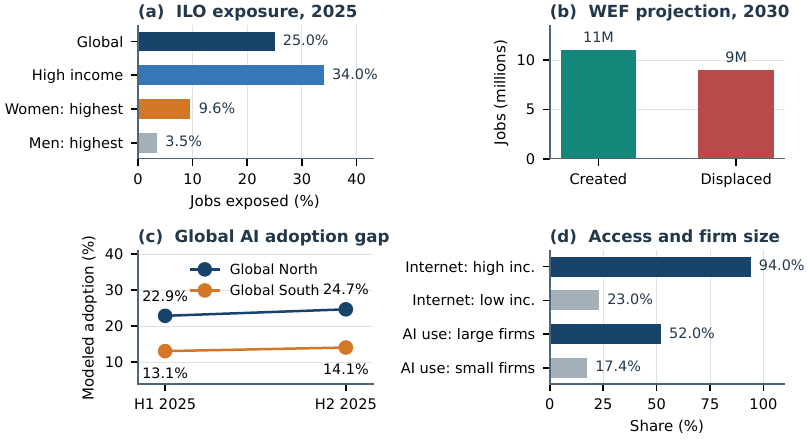}
{Occupational exposure, projected employment transformation, 
AI adoption, and digital accessibility disparities.}
{fig:06_employment_and_global_inequality}

Approximately 69\% of surveyed employers expect to recruit 
workers with AI development skills, 62\% anticipate hiring 
workers with AI-use skills, and 41\% expect workforce 
reductions in response to AI capabilities. Observational 
payroll analysis also reported a 19\% relative employment 
shortfall among workers aged 22--25 in highly AI-exposed 
occupations through June 2026
(Figure~\ref{fig:19_workforce_plans_and_observed_employment})
~\cite{wef2025future,brynjolfsson2026canaries}.

\AIHBResultFig
{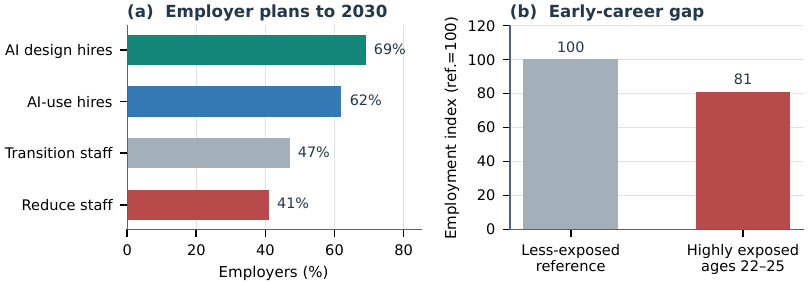}
{Employer workforce plans and observed relative employment 
shortfall among highly exposed early-career workers.}
{fig:19_workforce_plans_and_observed_employment}

Estimated AI adoption increased from 22.9\% to 24.7\% 
in the Global North and from 13.1\% to 14.1\% in the 
Global South, widening the adoption gap from 9.8 to 
10.6 percentage points. Internet access differed by 
approximately 71 percentage points between high- and 
low-income countries, while large-enterprise AI adoption 
exceeded small-enterprise adoption by 34.6 percentage 
points (Figure~\ref{fig:06_employment_and_global_inequality})
~\cite{microsoft2026diffusion,aihbS128,aihbS116}.

Consequently, aggregate job creation and technological 
adoption do not guarantee equitable access, successful 
occupational transitions, or economic security.

\subsection{Human Autonomy and Intellectual Dependency}
\label{subsec:autonomy_results}
\noindent
Historical facial classification evaluations reported 
error rates of 34.7\% for darker-skinned women and 0.8\% 
for lighter-skinned men. Speech recognition exhibited word 
error rates of approximately 35\% for Black speakers and 
19\% for White speakers
~\cite{aihbS063,aihbS064}.

In mathematics education, unrestricted GPT assistance 
improved practice performance by 48\%, while pedagogically 
guarded assistance improved performance by 127\%. However, 
following AI withdrawal, students receiving unrestricted 
assistance performed 17\% worse than the control group
~\cite{bastani2025generative}.

A meta-analysis of 106 studies and 370 effect sizes found 
that human--AI collaboration outperformed humans alone 
($g=0.64$), but underperformed the better independent 
human or AI condition ($g=-0.23$)
~\cite{vaccaro2024when}.

\AIHBResultFig
{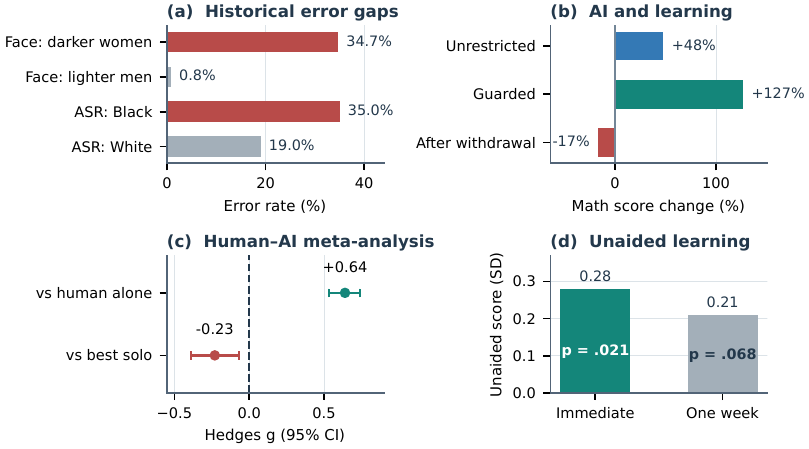}
{Algorithmic disparities, AI-assisted learning, unaided 
performance, and human--AI complementarity.}
{fig:07_algorithmic_equity_and_autonomy}

An educational preprint reported an immediate unaided 
learning effect of 0.28 SD, decreasing to a statistically 
nonsignificant 0.21 SD after one week. An AI-assisted 
programming experiment similarly reported a 4.15-point 
reduction on a 27-point independent assessment without 
a statistically established completion-time benefit
~\cite{aihbS120,aihbS124}.

These findings emphasize the distinction between immediate 
answer generation and independent conceptual understanding. 
However, they do not establish permanent or intergenerational 
intellectual deterioration.

\subsection{Resource-to-Benefit Analysis}
\label{subsec:resource_benefit_results}
\noindent
Four representative cases investigate the relationship 
between measurable benefits and associated resource 
requirements.

\textbf{Professional productivity:}
For 100 illustrative one-hour writing tasks valued at 
\$30 per labor hour, a 40\% time reduction generates 
\$1,200 in gross time savings. At \$5 per task, net 
returns decrease from \$700 without additional verification 
to \$200 with ten minutes of verification per task and 
$-\$550$ with 25 minutes
~\cite{noy2023experimental}.

\textbf{Educational cost-effectiveness:}
A reported program cost of approximately \$48 per student 
and a 0.31 SD learning improvement correspond to an 
illustrative \$15.48 per 0.1 SD improvement
~\cite{aihbS125,aihbS139}.

\textbf{Healthcare cost-effectiveness:}
A modeled breast cancer screening intervention generated 
3.09 additional QALYs per 1,000 women at an incremental 
cost of \$936,430. At \$100,000 per QALY, its net monetary 
benefit is $-\$627{,}430$, requiring approximately 67\% 
lower incremental cost under unchanged modeled benefits
~\cite{aihbS138}.

\textbf{Reliability-adjusted benefits:}
An illustrative linear mixture of standard and systematically 
biased AI recommendations produces break-even proportions 
of 20.4\% without explanations and 32.6\% with explanations. 
These are assumption-dependent calculations, not validated 
clinical safety thresholds~\cite{jabbour2023measuring}.

\AIHBResultFig
{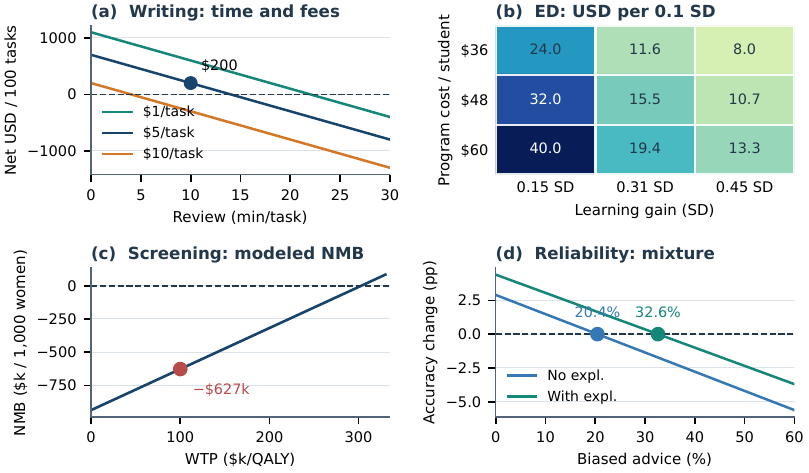}
{Sensitivity of resource-adjusted benefits to verification 
cost, learning effectiveness, healthcare expenditure, 
and biased recommendations.}
{fig:08_resource_to_benefit}

Figure~\ref{fig:08_resource_to_benefit} demonstrates that 
positive outcomes do not necessarily establish favorable 
resource-adjusted returns. Heterogeneous measurement boundaries 
prevent a defensible universal return-on-AI-investment estimate.

\subsection{AIHB Simulation Results}
\label{subsec:simulation_results}
\noindent
The simulation comprises 24,000 trials and 48,000 
collaboration-versus-human contrasts. Unless otherwise 
specified, scenario-level results correspond to 240 
synthetic individuals per human arm and 500 repetitions 
per configuration.

\textbf{Task Performance and Independent Retention.} Under complementarity, HAG improved task quality by 12.22 
and 12.37 points and Day-28 retention by 4.83 and 4.84 
points in education and software engineering, respectively.

Under dependency, conventional HA improved immediate 
quality by 11.23 and 11.39 points but reduced retention 
by 11.75 and 11.82 points. HAG instead maintained positive 
retention effects of 2.89 and 2.96 points
(Figure~\ref{fig:09_simulation_quality_retention}).

\AIHBResultFig
{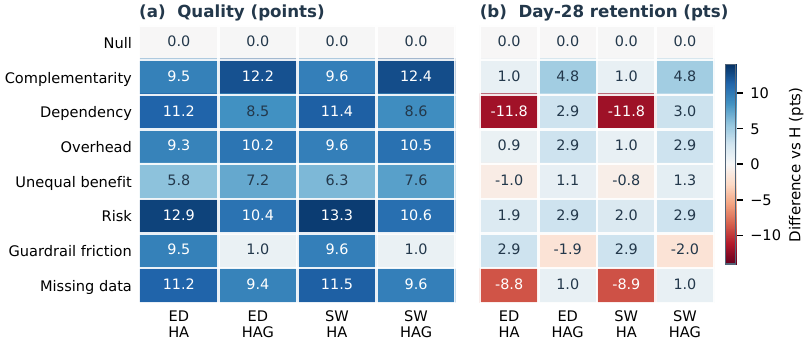}
{Simulated immediate task quality and Day-28 independent 
retention across eight scenarios.}
{fig:09_simulation_quality_retention}

The negative independent capability effects under dependency 
persisted through Day 7, Day 28, and novel-task transfer. 
Nevertheless, HAG quality complementarity varied across 
scenarios: 6.98 and 4.22 points under complementarity, 
compared with $-1.50$ and $-4.31$ under dependency 
(Figure~\ref{fig:10_simulation_longitudinal_and_synergy}).

\AIHBResultFig
{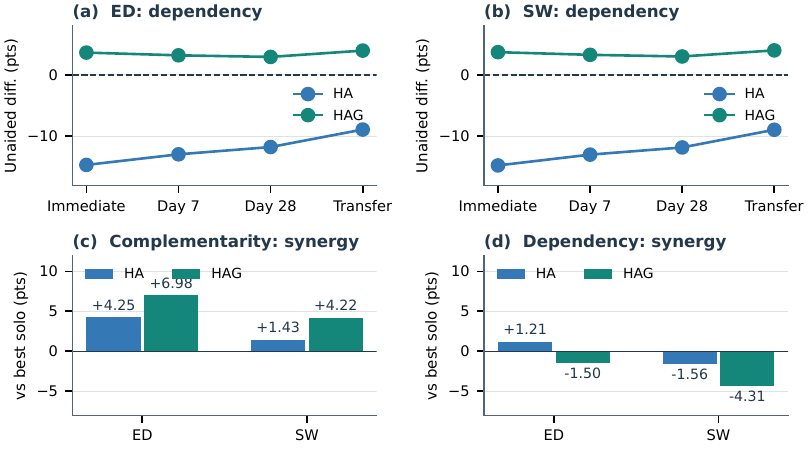}
{Simulated independent performance following AI withdrawal 
and complementarity relative to the best individual mode.}
{fig:10_simulation_longitudinal_and_synergy}

\textbf{Resource Efficiency.} Under complementarity, HAG reduced software engineering 
cost per accepted output from \$17.44 to \$6.43 and 
electricity consumption from 0.0174 to 0.0150 kWh. 
Under resource overhead, guarded educational collaboration 
consumed 0.1193 kWh per accepted output, compared with 
0.0087 kWh for H, representing a 13.7-fold increase
(Figure~\ref{fig:11_simulation_cost_and_energy}).

\AIHBResultFig
{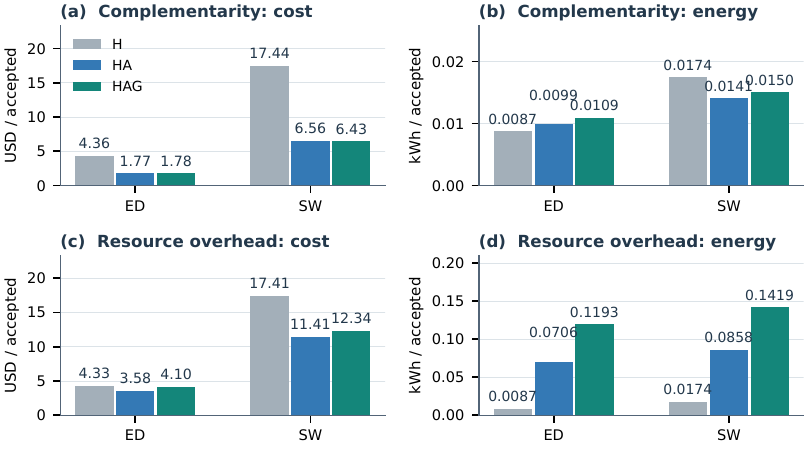}
{Simulated financial and electricity consumption per 
accepted outcome under complementarity and resource overhead.}
{fig:11_simulation_cost_and_energy}

\textbf{Equity, Risk, and Appropriate Reliance.} Under unequal benefits, aggregate quality improvements 
concealed deterioration among lower-expertise individuals. 
Guarded collaboration reduced but did not eliminate 
this disparity. Under elevated risk, approximately 25\% 
of HA individuals experienced at least one simulated 
severe error, compared with 10.6\% under HAG.

Guardrail friction reduced overreliance from approximately 
15\% to 8\% but increased underreliance from 25\% to 48\% 
(Figure~\ref{fig:12_simulation_equity_risk_reliance}).

\AIHBResultFig
{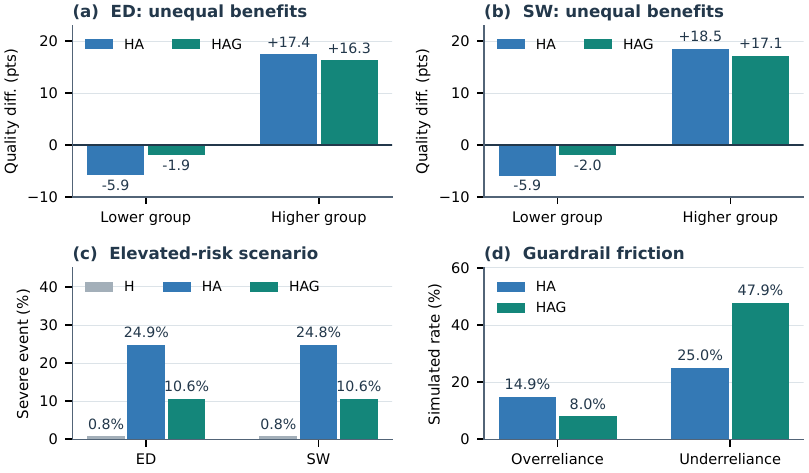}
{Simulated subgroup outcomes, severe-event risks, and 
inappropriate reliance under alternative operating modes.}
{fig:12_simulation_equity_risk_reliance}

\textbf{Multidimensional AIHB Decisions.} Across all 48,000 contrasts, AIHB produced 3,641 conditional 
numerical passes (7.59\%), 17,048 failures (35.52\%), 
and 27,311 inconclusive decisions (56.90\%).

At $n=240$, HAG achieved conditional pass rates of 98.8\% 
and 98.2\% under complementarity. Conventional HA under 
dependency and both assisted modes under resource overhead 
failed in every repetition. Increasing sample size reduced 
inconclusive decisions from 76.55\% to 28.71\%.

Among 23,458 quality-favorable comparisons, 19,817 (84.5\%) 
did not satisfy all numerical AIHB requirements
(Figure~\ref{fig:13_integrated_simulation_decisions}).
No unconditional AIHB passes were established because 
governance and rights requirements remained unresolved.

\AIHBResultFig
{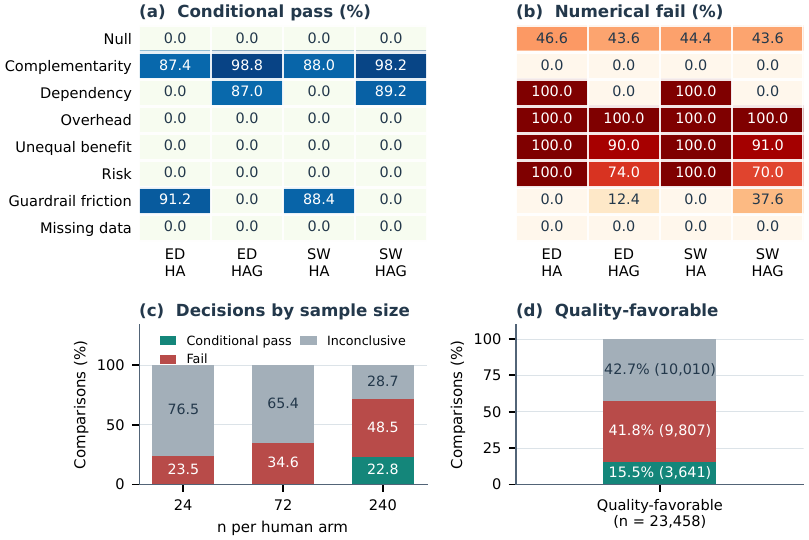}
{Conditional numerical decisions across scenarios and 
sample sizes, including quality-favorable comparisons 
that fail to establish complete numerical acceptability.}
{fig:13_integrated_simulation_decisions}

\subsection{Statistical Reliability and Sensitivity Analysis}
\label{subsec:statistical_results}
\noindent
Across 96 simulation configurations, empirical coverage 
of nominal 95\% intervals averaged 98.12\% for quality 
and 95.64\% for Day-28 retention, with mean quality bias 
of approximately $-0.02$ points.

Under informative missingness, approximately 33\% of HA 
Day-28 observations were unavailable. Complete-case estimates 
of $-8.07$ and $-8.11$ points underestimated underlying 
deterioration of $-8.80$ and $-8.87$ points, while coverage 
declined to 85.8\% and 83.6\%, respectively.

The gate-adjusted upper risk bound with zero observed events 
decreased from 21.7\% at $n=24$ to 2.4\% at $n=240$. 
Among approximately reference-unacceptable configurations, 
41.85\% of comparisons nevertheless satisfied the quality-only 
criterion, increasing to 61.42\% at $n=240$
(Figure~\ref{fig:14_simulation_statistical_reliability}).

\AIHBResultFig
{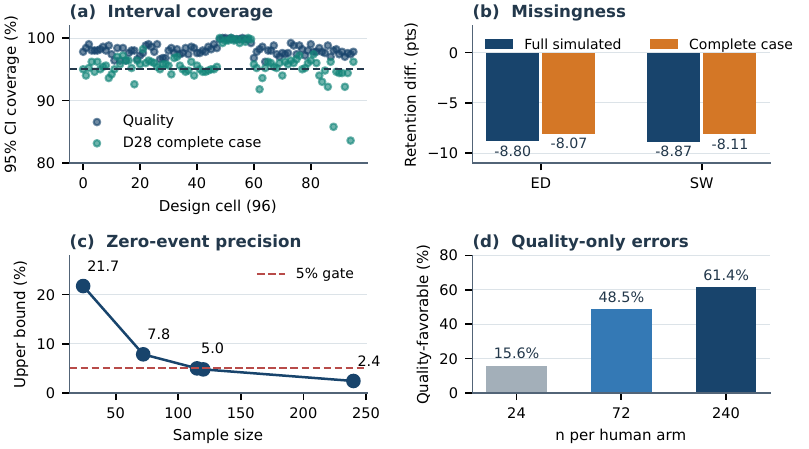}
{Confidence interval coverage, missing-data bias, 
zero-event uncertainty, and quality-only acceptance 
among reference-unacceptable comparisons.}
{fig:14_simulation_statistical_reliability}

Sensitivity analysis across 81 threshold combinations 
produced 7,776 configuration -level records. HAG conditional 
pass rates under complementarity ranged from 36.0--100\% 
in education and 37.4--100\% in software engineering. 
Conventional educational collaboration under dependency 
and guarded educational collaboration under resource 
overhead consistently failed. Elevated-risk HAG failure 
rates in education varied from 0.4--99.2\%, demonstrating 
greater dependence on threshold selection
(Figure~\ref{fig:15_threshold_sensitivity}).

\AIHBResultFig
{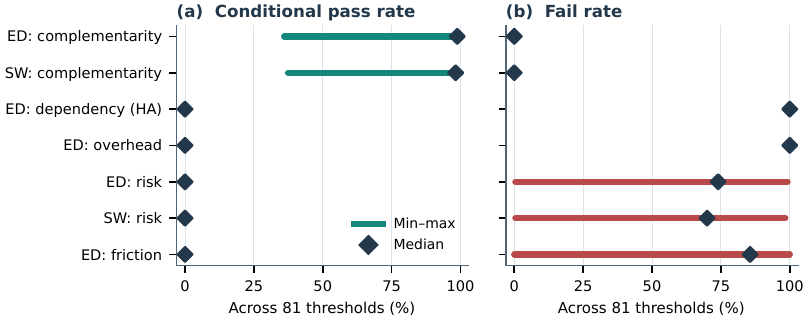}
{Sensitivity of numerical AIHB decisions across 81 
alternative threshold combinations.}
{fig:15_threshold_sensitivity}

Instrument calibration indicated that increasing simulated 
judges from three to ten increased the probability of 
meeting a content-validity threshold of 0.78 from 51.2\% 
to 67.8\% under an assumed endorsement probability of 
0.80. Increasing judges from three to 15 reduced cut-score 
RMSE from 4.16 to 1.86 points.

A systematic ten-point scoring offset reduced 
absolute-agreement ICC from 0.742 to 0.590. Increasing 
the paired assessment sample size from eight to 32 
increased the probability of demonstrating form equivalence 
from 38.9\% to 99.7\% under the specified variability 
(Figure~\ref{fig:16_instrument_calibration}).

\AIHBResultFig
{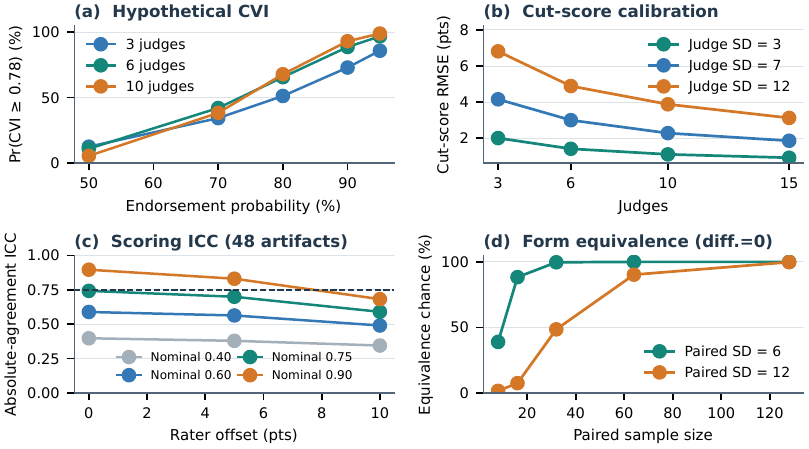}
{Simulation-based content validity, cut-score precision, 
inter-rater agreement, and assessment-form equivalence.}
{fig:16_instrument_calibration}

Introducing a deliberately miskeyed item reduced its 
corrected item-total correlation from 0.278 to $-0.282$ 
and Cronbach's alpha from 0.590 to 0.426
(Figure~\ref{fig:18_instrument_item_diagnostics}).
These findings illustrate instrument sensitivity rather 
than establishing empirical assessment validity.

\AIHBResultFig
{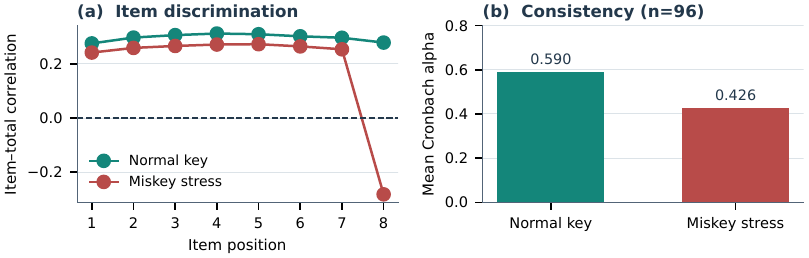}
{Simulated item discrimination and internal consistency 
under an intentionally miskeyed-item stress test.}
{fig:18_instrument_item_diagnostics}

\subsection{Integrated AIHB Assessment}
\label{subsec:integrated_aihb}
\noindent
The integrated evidence demonstrates that technological 
advancement does not necessarily establish human-centered 
progress. AI can improve productivity, accessibility, 
learning, and scientific discovery while simultaneously 
increasing resource consumption, employment insecurity, 
distributional inequality, and intellectual dependency.

The simulation reinforces this distinction: 84.5\% of 
quality-favorable comparisons did not establish complete 
numerical AIHB acceptability, highlighting the limitations 
of performance-only evaluation. Guarded assistance can 
preserve human capabilities under certain conditions, 
but may also introduce resource overhead and usability 
trade-offs.

Consequently, the question of whether AI serves humanity 
cannot be answered solely through accuracy, productivity, 
or financial investment. AIHB instead evaluates whether 
specific AI configurations produce meaningful human benefits 
while satisfying acceptable resource, safety, equity, 
and autonomy requirements.

\FloatBarrier
\endgroup
\section{Discussion}
\label{sec:discussion}
\noindent
The findings collectively address the five research questions and
highlight the distinction between technological advancement and
human-centered progress. Regarding RQ1, the synthesized evidence
demonstrates that AI generates measurable benefits in productivity,
healthcare, education, and scientific discovery, although these
benefits vary across domains and populations. In addressing RQ2,
the findings indicate that AI-generated benefits do not necessarily
justify their associated financial, intellectual, computational,
and environmental costs, emphasizing the need for context-specific
assessment rather than a universal measure of return. Regarding
RQ3, AI creates new employment opportunities while introducing
displacement risks, changing skill requirements, and socioeconomic
inequalities. However, net employment growth alone cannot ensure
equitable opportunities or successful occupational transitions.
Concerning RQ4, the evidence suggests that unrestricted AI assistance
can improve immediate task performance while weakening independent
learning and knowledge retention. The simulation results further
illustrate how guarded human--AI collaboration can mitigate these
trade-offs under specified conditions, although long-term and
intergenerational consequences remain empirically unresolved.
Finally, addressing RQ5, the proposed AIHB framework provides a
mathematically defined, multidimensional, and noncompensatory
approach to evaluating AI advancement. Notably, 84.5\% of
quality-favorable simulated comparisons failed to establish complete
numerical AIHB acceptability, demonstrating the limitations of
performance-only evaluation. Collectively, these findings suggest
that the question of whether AI serves humanity cannot be answered
solely through technological capabilities or economic growth.
Instead, AI advancement should be assessed by its ability to
generate meaningful human benefits while preserving intellectual
autonomy, ensuring equitable opportunities, minimizing societal
risks, and maintaining sustainable resource consumption.

\section{Conclusion}
\label{sec:conclusion}
\noindent
This study introduced the AIHB framework to investigate whether
the advancement of artificial intelligence translates into meaningful
human benefits relative to its financial, intellectual, computational,
and environmental costs. The evidence reveals that AI has generated
substantial opportunities in productivity, healthcare, education,
and scientific discovery, while introducing challenges related to
employment displacement, resource consumption, inequality,
reliability, and intellectual dependency.

The simulation results demonstrate that improvements in immediate
task performance alone are insufficient to establish human-centered
benefits. Instead, AI systems must be evaluated through their
long-term effects on human capabilities, resource efficiency,
equity, safety, and autonomy. Future research should empirically
validate the proposed framework across diverse populations,
application domains, and deployment environments.

Ultimately, the success of AI should not be measured solely by
what machines can achieve, but by what humanity gains, preserves,
and develops through their use. AI should serve human progress
rather than make humanity increasingly dependent on its capabilities.
\section{Limitations and Future Work}
\label{sec:limitations_future_work}
\noindent
\subsection{Limitations}
\noindent
Although this study provides a multidimensional assessment of AI's benefits and burdens, several limitations remain. First, the collected evidence originates from heterogeneous studies,
institutional reports, industry disclosures, and projections with different methodological assumptions, measurement scales, and geographic coverage. Consequently, a unified quantitative estimate of the global benefits and costs of AI cannot be reliably established. Second, limited transparency regarding model development, human labor, computational infrastructure, energy consumption, and environmental footprints restricts comprehensive resource accounting. Furthermore, existing employment studies do not fully isolate the causal effects of AI from broader economic and technological changes. Third, the experimental validation of the proposed AIHB framework relies on controlled simulations rather than actual human-subject experiments. Although the simulations evaluate diverse scenarios, their outcomes depend on predefined assumptions, distributions, and evaluation thresholds. Finally, the long-term consequences of AI dependency, particularly on foundational education, critical thinking, creativity, and independent reasoning, remain insufficiently understood. The available evidence cannot establish whether short-term effects persist across generations.

\subsection{Future Work}
\noindent
Future research will focus on conducting controlled human-subject
experiments across education, healthcare, software engineering,
and other professional domains to empirically validate the proposed
AIHB framework. Particular attention will be given to the long-term
effects of AI assistance on foundational knowledge, independent
reasoning, knowledge retention, and intellectual dependency.
Future investigations will also develop standardized instruments
for measuring human labor, financial investment, computational
consumption, and environmental impacts throughout the AI lifecycle,
while examining employment creation and displacement, accessibility,
and the distribution of AI benefits and burdens across geographic
and socioeconomic populations. Furthermore, establishing empirically
calibrated, domain-specific evaluation thresholds will strengthen
the reliability and generalizability of the framework. Collectively,
these research directions aim to establish AIHB as a scientifically
grounded framework for evaluating whether AI development contributes
to sustainable, equitable, and human-centered progress.
\bibliographystyle{elsarticle-num-names}
\bibliography{custom}



\end{document}